%% file: main.tex
\documentclass[12pt]{article}
\usepackage[utf8]{inputenc}
\usepackage{geometry}
\usepackage{graphicx}
\usepackage{hyperref}
\usepackage{booktabs}
\usepackage{longtable}
\usepackage{textcomp}
\usepackage{parskip}
\usepackage{enumitem}
\usepackage[font=footnotesize, labelfont=bf]{caption}
\usepackage{pdfpages}
\usepackage[style=numeric-comp, sorting=none]{biblatex}
\appto{\bibsetup}{\raggedright}

\let\cite=\supercite

\title{Robust prediction of colorectal cancer death from histopathology images using deep learning}
\date{}

\begin{document}

\hypersetup{pageanchor=false}
\pagestyle{empty}

\maketitle
\thispagestyle{empty}
\vspace{-2em} 

\input{01_authors}
\input{02_abstract}

\clearpage
\pagestyle{plain}
\pagenumbering{arabic}
\hypersetup{pageanchor=true}

\input{03_introduction}
\input{04_materials_methods}
\input{05_results}
\input{06_discussion}
\input{07_declarations}

\clearpage
\printbibliography

\clearpage
\input{09_appendix}

\clearpage


\section*{Supplementary material}

# Protocol Amendment

# Corrections to the protocol:

# External validation of deep learning marker for predicting colorectal cancer outcome from histopathology section images

**26.05.2025**

After finalizing the protocol, we identified minor errors in the selection of samples in the validation cohort. The errors are related to the “Scanned by TransSCOT” arm in figure 4.1, and the corresponding description on page 27. The errors are:

1. In the first exclusion box under “Scanned by TransSCOT” in figure 4.1 on page 27, the number of patients excluded due to “no tumour in colorectal tissue” was reported to be 99. That correct number is 100. That changed the total number of excluded patients in that box from 2019 to 2020.
2. The total number of patients with good quality external slide images is then 1106, instead of 1107 reported in the protocol.
3. In the next exclusion box, 50 patients were reported excluded due to “tumour region differed at least 10% between received section and external slide image”. The correct number is 47. 2 patients were reported excluded due to “received sections and external slide images not from same block”. The correct number is 1. That changed the total number of exclusions in this box from 60 to 56.
4. The correct number of patients with external slide image and corresponding section received at ICGI is 1050, and not 1047 as reported in the protocol.
5. The correct number of patients with slide images from all six scanners is 868, and not 867 as reported in the protocol.

The corrected version of Protocol Figure 4.1 is displayed on the next page.

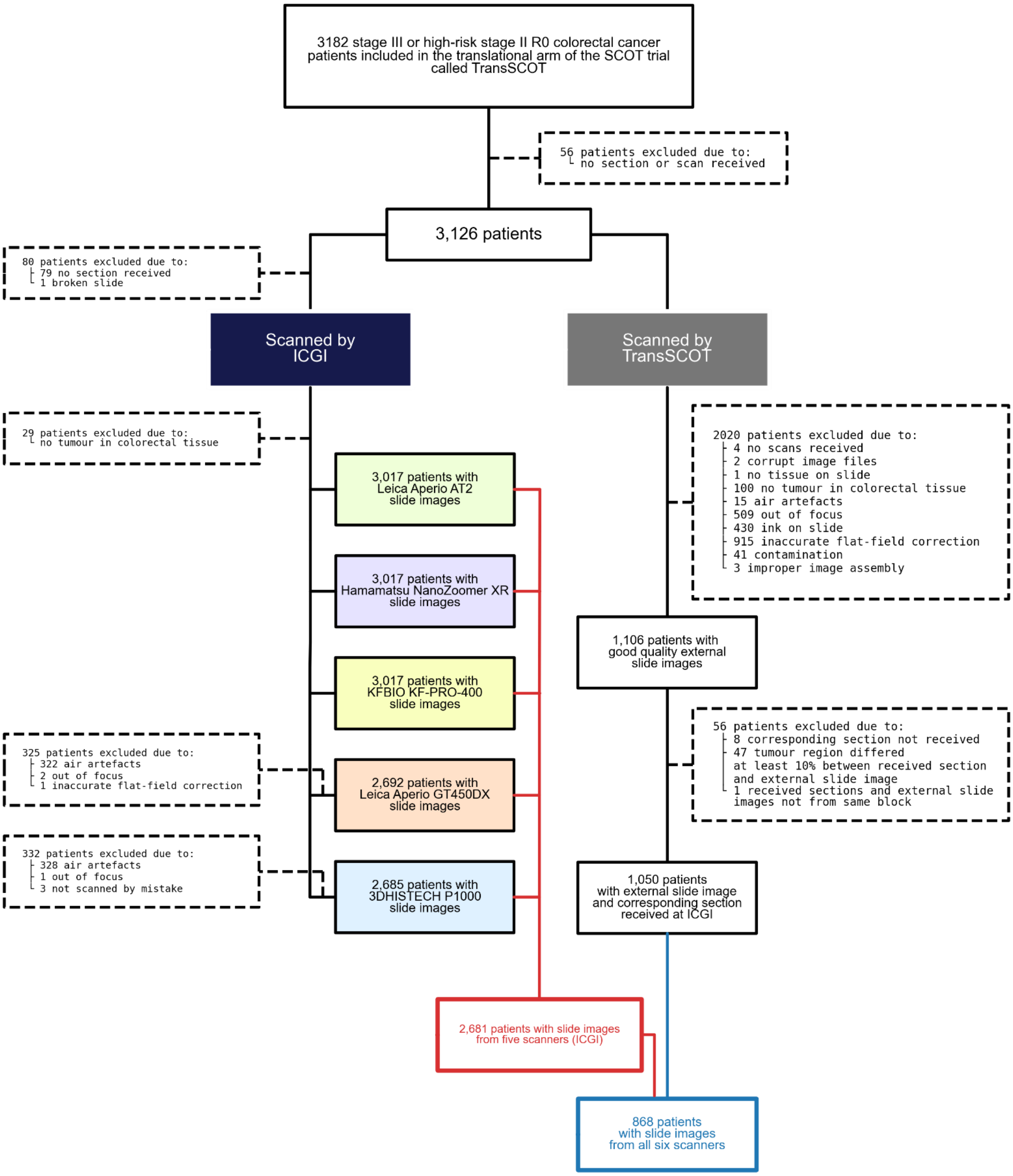


**Correct version of Protocol Figure 4.1**

There is also one error in the description of the QUASAR2 cohort (Protocol 3.1.6 and Protocol Figure 3.5). One patient withdrew their consent, and that patient was excluded from the cohort. The correct number of patients in the QUASAR2 cohort is therefore 1117, and not 1118 as reported in the protocol. This error was detected before selecting the final model, and before performing the validation, but the protocol was not updated accordingly.



\end{document}

%% file: 01_authors.tex
\noindent Joakim Kalsnes$^{1}$, Ole-Johan Skrede$^{1}$, Knut Liest{\o}l$^{1}$, Enric Domingo$^{2,3}$, Sepp De Raedt$^{1}$, Ily{\'a} Kostolomov$^{1}$, Audun L Henriksen$^{1}$, Jennifer Hay$^{4}$, Wanja Kildal$^{1}$, Samuel Knudsen$^{1}$, Robert W Williams$^{5}$, Manohar Pradhan$^{1}$, John Arne Nesheim$^{1}$, Hanne A Askautrud$^{1}$, Marna L Kj{\ae}reng$^{1}$, Karolina Cyll$^{1}$, Joanne Edwards$^{6}$, TransSCOT group$^{\dagger}$, Arild Nesbakken$^{7,8}$, Neil A Shepherd$^{9}$, Ian Tomlinson$^{2}$, Jeanine M L Roodhart$^{10}$, J{\o}rgen Smeby$^{11}$, Yoshiaki Nakamura$^{2,12,13}$, Rachel S Kerr$^{2}$, Marco Novelli$^{14}$, Tarjei S Hveem$^{1}$, David N Church$^{15,16}$, David J Kerr$^{17}$, Andreas Kleppe$^{*1,18,19}$

\vspace{0.5em}

\begin{enumerate}[nosep, leftmargin=*]
    \item Institute for Cancer Genetics and Informatics, Oslo University Hospital, Oslo, Norway
    \item Department of Oncology, University of Oxford, Oxford, UK
    \item CRUK Beatson Institute of Cancer Research, Garscube Estate, Glasgow, UK
    \item Glasgow Tissue Research Facility, University of Glasgow, Queen Elizabeth University Hospital, Glasgow, UK
    \item Area for Improvement and Digital Transformation, Norwegian Offshore Directorate, Stavanger, Norway
    \item School of Cancer Sciences, Wolfson Wohl Cancer Research Centre, University of Glasgow, Garscube Estate, Glasgow, UK
    \item Institute of Clinical Medicine, University of Oslo, Oslo, Norway
    \item Department of Gastrointestinal Surgery, Oslo University Hospital, Oslo, Norway
    \item Gloucestershire Cellular Pathology Laboratory, Cheltenham General Hospital, Cheltenham, UK
    \item Department of Medical Oncology, University Medical Center Utrecht, Utrecht University, Utrecht, the Netherlands
    \item Department of Oncology, Oslo University Hospital, Oslo, Norway
    \item Department of Gastrointestinal Oncology, National Cancer Center Hospital East, Kashiwa, Japan
    \item Translational Research Support Office, National Cancer Center Hospital East, Kashiwa, Japan
    \item Research Department of Pathology, University College London, London, UK
    \item Centre for Human Genetics, University of Oxford, Oxford, UK
    \item Oxford NIHR Comprehensive Biomedical Research Centre, Oxford University Hospitals NHS Foundation Trust, John Radcliffe Hospital, Oxford, UK
    \item Nuffield Division of Clinical Laboratory Sciences, University of Oxford, Oxford, UK
    \item Department of Informatics, University of Oslo, Oslo, Norway
    \item Centre for Research-based Innovation Visual Intelligence, UiT The Arctic University of Norway, Troms{\o}, Norway
\end{enumerate}

\vspace{0.5em}

\noindent $^*$Corresponding author:\\
Andreas Kleppe, PhD\\
Research Director, Institute for Cancer Genetics and Informatics, Oslo University Hospital, NO-0424 Oslo, Norway.\\
E-mail: andrekle@ifi.uio.no\\
Phone: +4791182661\\

$^\dagger$The individual names of the TransSCOT Trial Management Group are listed in the Appendix to the main manuscript, and the individuals should be listed as collaborators.

%% file: 02_abstract.tex
\clearpage
\section*{Abstract}
\textbf{Background}\\
Personalising adjuvant therapy in early-stage colorectal cancer (CRC) requires more precise prognostic markers. Although numerous artificial intelligence-based systems have been proposed, none have reached routine clinical implementation. A main challenge is the lack of robustness to inter-laboratory and equipment-related variability. 

\textbf{Objective}\\
We aimed to develop and validate a method allowing consistent and accurate prognostic assessment in early-stage CRC.

\textbf{Design}\\
To enhance robustness, we employed a novel training framework that enforces consistent scoring of corresponding image regions obtained from two different scanners. The robust DoMore-v1-R-CRC marker was developed using five cohorts comprising 3365 patients operated for CRC. The Combined Analysis of Pathologists and Artificial Intelligence (CAPAI) system integrates DoMore-v1-R-CRC, pT, pN, and number of lymph nodes sampled. External validation of the systems followed a predefined protocol and included whole-slide images from 3073 SCOT trial patients.

\textbf{Results}\\
The DoMore-v1-R-CRC marker strongly predicted cancer-specific survival (CSS) with a HR for poor vs. good prognosis of 3.70 (95\% CI 2.92-4.69). When applied to slides imaged on five different scanners, the marker demonstrated similar or better prognostic performance, with over fivefold lower inconsistency compared to previous state-of-the-art approaches. The DoMore-v1-R-CRC marker also performed consistently on slides prepared and imaged at different laboratories. CAPAI strongly predicted CSS with a HR for high-risk vs. low-risk of 8.00 (5.79-11.05). 

\textbf{Conclusions}\\
The DoMore-v1-R-CRC marker obtains vastly superior robustness compared to previous state-of-the-art models, promoting safe decentralised use. When integrated with clinicopathological characteristics, it facilitates more personalised adjuvant therapy for patients with early-stage CRC in routine clinical practice.

%% file: 03_introduction.tex
\clearpage
\section*{Introduction}
Colorectal cancer (CRC) remains the second leading cause of cancer-related mortality worldwide.\cite{Bray2024} For patients with stage II and III colon cancer, surgical resection is the standard-of-care, with subsequent adjuvant chemotherapy (ACT) administered based on traditional clinicopathological risk factors.\cite{Argiles2020} However, although ACT is routinely recommended for high-risk stage II and stage III patients, the treatment is only useful for 15-25\% of treated patients, implying that the majority of patients are exposed to short- and long-term toxicities without benefit.\cite{Yoshino2019} Conversely, despite current treatment protocols, nearly 30\% of patients with stage II/III disease experience recurrence,\cite{Grothey2018} highlighting the urgent need to implement more precise risk stratification approaches.

Risk stratification systems based on deep learning have shown great potential, but none have yet entered widespread clinical use or been assessed in randomised controlled trials.\cite{Cyll2025} The limited implementation reflects not only validation hurdles and regulatory challenges, but also technical limitations.\cite{Marra2025} Reflecting this, ESMO basic requirements mandate that AI biomarkers demonstrate consistency across variations in sample preparation, imaging devices, and laboratory protocols.\cite{Aldea2026}

In pathology, the last decade has brought a massive development of computational methods, particularly deep learning-based approaches, for analysing histopathological whole-slide images (WSIs).\cite{Song2023} While early CRC prognostic models showed promise, many lacked the external validation necessary for generalisability.\cite{Kleppe2021} However, in 2019 Kather et al. demonstrated a substantial ability to predict patient survival in external cohorts.\cite{Kather2019} In 2020, we reported the first external validation of an end-to-end-trained deep learning model in this setting, achieving a hazard ratio (HR) of 3.84 between prognostic groups in external validation on 1122 patients.\cite{Skrede2020} Subsequent studies confirmed the strong prognostic potential of deep learning-based biomarkers and highlighted various factors relevant to their usability; a recent review identified 13 methods for prognosis, and another 26 for detection of CRC molecular biomarkers such as MSI.\cite{Marra2025} Jiang et al. demonstrated strong generalisability across diverse populations by validating their approach on 4428 patients from three independently collected and processed external cohorts.\cite{Jiang2024} Meanwhile, robustness to differences in equipment and laboratory settings has received less attention, and comparably few solutions exist beyond artificial dataset augmentation and stain normalisation. Even for recent pathology foundation models, we and others have found robustness to technical variation lacking.\cite{Henriksen2026, Huang2025, Carloni2025, Vaidya2024, Mulliqi2025}

The main aim of the current study was to enable robust and equitable assessments of CRC prognosis by developing and rigorously validating a deep learning-based method providing high prognostic performance and consistent predictions across different equipment and sample handling, thereby promoting safe decentralised use of a prognostic marker to personalise adjuvant therapy of early-stage CRC.

%% file: 04_materials_methods.tex
\section*{Materials and Methods}
Figure 1 provides an overview of the datasets used and the development and validation of the new method. The study was approved by the Regional Committees for Medical and Health Research Ethics (REK) in Norway (number 747764).

\subsection*{Training cohort}
Data from four cohorts of CRC-patients were used to train the models (Figure 1A). Three cohorts were based on consecutive series of stage I-III patients treated at Akershus University Hospital, Norway, 1988-2000,\cite{Bondi2005} Aker University Hospital, Norway, 1993-2003,\cite{Danielsen2018} and Gloucester, UK, 1988-1996 included in the Gloucester Colorectal Cancer Study.\cite{Petersen2002} The fourth cohort consisted of stage II-III patients included 2002-2004 in the VICTOR trial (ISRCTN98278138).\cite{Midgley2010} Additional inclusion criteria were non-synchronous CRC, no residual tumour, and slides with haematoxylin and eosin (H\&E)-stained tumour tissue sections of adequate quality (supplemental Protocol section 3.1).

To establish clear ground truth, the trainings only included patients under 85 years and either with over 5 years follow-up post-surgery and no record of recurrence or cancer-specific death (``distinct good''), or who died from cancer between 30 days (inclusive) and 3 years (exclusive) post-surgery (``distinct poor''). Patients not meeting either criterion formed the non-distinct group used for model selection during tuning.

\subsection*{Tuning and test cohorts}
The tuning cohort consisted of stage II-III CRC patients from 170 hospitals in seven countries, recruited to the QUASAR 2 trial (ISRCTN45133151, Figure 1A).\cite{Kerr2016} It was used to select models, and along with the non-distinct group described above to determine score classification thresholds. Additionally, in the early development phase, an anonymised dataset was used to assess the model’s consistency across scanners and laboratories (supplemental methods section 1.1).

\subsection*{Validation cohort}
The marker was validated according to the predefined protocol (supplemental Protocol) designed in accordance with the Protocol Items for External Cohort Evaluation of a deep learning System (PIECES) recommendations.\cite{Kleppe2021} This independent dataset comprised patients from TransSCOT, the translational arm of the SCOT trial (ISRCTN59757862).\cite{Iveson2018} Inclusion criteria included age $\geq$18 years, have undergone curative resection for stage III or high-risk stage II CRC, WHO performance status 0 or 1, adequate organ function, and life expectancy exceeding 5 years based on non-cancer related diseases (for other criteria, see supplemental Protocol section 4). Patients were randomised to 3 or 6 months of adjuvant oxaliplatin-fluoropyrimidine therapy. The trial concluded that 3 months of treatment is not inferior to 6 months.\cite{Iveson2018}

\input{figure1}

\subsection*{Sample preparation}
Slides from the VICTOR cohort were prepared and stained in Oxford, UK. Slides from the SCOT cohort were prepared in Glasgow and stained at the Institute for Cancer Genetics and Informatics (ICGI), Oslo, Norway. All other slides were prepared and stained at ICGI. The slides were made by staining the formalin-fixed and paraffin-embedded (FFPE) tissue block sections with H\&E. Tissue sections were cut at 3 \textmu m thickness in the training and tuning cohorts and at 5 \textmu m in the validation cohort. WSIs were acquired at 40$\times$ magnification. For the training cohort, only Aperio AT2 (Leica Biosystems, Germany) and NanoZoomer XR (Hamamatsu Photonics, Japan) were used, while three additional scanners were used in tuning and validation: Aperio GT 450 DX (Leica Biosystems, Germany), KF-PRO-400 (KFBIO, China), and Pannoramic 1000 (3DHISTECH, Hungary).  For the validation, ICGI also received digital WSIs (hereafter named “original sections”) based on 4 \textmu m-slides cut, prepared and scanned in Glasgow, UK (2575 on 20× and 441 on 40× magnification), using one of two other Hamamatsu Photonics scanners, the NanoZoomer 2.0-HT (95\% of the WSIs) or NanoZoomer S60 (5\%). All WSIs were quality assessed according to established routines at ICGI (supplemental methods section 1.2).

Tumour areas were automatically segmented using a predefined pan-cancer deep learning model optimised for segmenting tumour in WSIs (supplemental Protocol section 3.3).\cite{Skrede2026} The segmented area was partitioned into multiple non-overlapping image tiles at 10$\times$ and 40$\times$ magnifications, where a 40× tile represents a physical size of approximately 0.12$\times$0.12 mm$^{2}$. For the training, each NanoZoomer XR WSI was automatically registered to the corresponding Aperio AT2 WSI to extract tiles representing the same physical region (Figure 1B; supplemental Protocol section 3.6). The segmentation of the validation cohort was carried out before concluding the protocol, with tumour regions delineated in all 3017 Aperio AT2 WSIs.

\subsection*{Robust model}
The DoMore-v1-Robust-colorectal cancer (DoMore-v1-R-CRC) marker was developed through end-to-end training of the DoMore-v1 network, as previously described for DoMore-v1-CRC (supplemental Protocol section 3.8). Multiple-instance learning with a bag size of 64 image tiles was used, and a first step towards improved robustness was enhancing augmentation by increasing ranges and types of distortions (for precise description, see supplemental Protocol section 3.9). Secondly, training with independent augmentations on each instance in a bag was changed to equal augmentation on all instances but independent for different bags. Finally, the classification loss was complemented by a mean-square error loss that guides the training to produce similar scores for corresponding tiles, i.e., images of the same physical region acquired on two different scanners (supplemental Protocol section 3.8). The paired tiles loss was placed at the output of the convolutional neural network part of the DoMore-v1 network, before pooling the instances in a bag to one feature vector.

The training and tuning were otherwise similar as previously, providing one 10$\times$ and one 40$\times$ ensemble model producing prediction scores between 0 (good outcome) and 1 (poor outcome); their average was defined as the continuous DoMore-v1-R-CRC score (Figure 1C; supplemental methods section 1.3).

\subsection*{Classification}
The 10$\times$ (and 40$\times$) ensemble score was dichotomised to produce a 10$\times$ (and 40$\times$) classification by using a suitable threshold determined by evaluations in the tuning cohort (supplemental Protocol section 3.12). DoMore-v1-R-CRC marker assigned good or poor prognosis based on consensus of both ensemble classifiers, while differing results were classified as uncertain. An integration of the categorical marker, pT stage, pN stage and number of lymph nodes sampled defined the clinical decision support system (CDSS) termed Combined Analysis of Pathologists and Artificial Intelligence (CAPAI), which classifies patients into low, intermediate or high risk similarly as described previously \cite{Kleppe2022} (supplemental Protocol section 3.13). A new four-grouped marker was defined by categorising the DoMore-v1-R-CRC score into four risk groups using the tuning cohort and the non-distinct outcome patients to select thresholds (supplemental Protocol section 3.12).

\subsection*{Statistical analysis}
The primary and secondary analyses were predefined in the validation protocol (supplemental Protocol section 5.1-5.2). The main objective was to evaluate the new robust methodology through assessing the robustness and prognostic ability of the DoMore-v1-R-CRC marker and score, alone and in relation to its predecessors: the DoMore-v1-CRC marker \cite{Skrede2020} and the CE-marked variant with Macenko image normalisation, hereafter named DoMore-v1-CE-CRC (supplemental Protocol section 5.1-5.2).

The primary analysis measures the prognostic performance of the DoMore-v1-R-CRC marker by calculating HRs with 95\% confidence intervals (CIs) using Cox proportional hazard regression and P-value using the Mantel-Cox log-rank test, consistent with the original validation of the DoMore-v1-CRC.\cite{Skrede2020} The pre-selected endpoint was 5-year cancer-specific survival (CSS). The secondary analyses evaluate robustness, compare the proposed marker with previous DoMore-v1 markers on robustness and prognostic performance and validate the CDSS and the four-category marker (supplemental Protocol section 5.2). The robustness metric used was inconsistency between scanner scores (for precise definition, see supplemental methods section 1.4.1). Post-hoc analyses included additional analyses of the original sections from the SCOT cohort and the development of CDSSs based on regression analyses (supplemental methods section 1.5).

Both the classifier and the continuous score were evaluated in multivariable Cox models. Associations between markers were evaluated with Spearman’s correlation coefficients. Bias-corrected and accelerated bootstrap CIs were computed for c-indices,\cite{Harrell1996} inconsistency, HRs and scanner agreement using 10,000 bootstrap replicates and an acceleration constant estimated using leave-one-out cross-validation. Time to CSS was calculated from date of randomisation to date of cancer-specific death or loss to follow-up. A two-sided P$<$0.05 was considered significant. Survival analyses were done with Stata/SE 18.1 and Python 3.8 with lifelines (0.27.8).

\subsection*{Patient and public involvement}
\enlargethispage{\baselineskip}
At ICGI, we have a panel of patient representatives where the representatives from the NORILCO ("Norsk forening for stomi, reservoar og mage- og tarmkreft") association are particularly relevant for this study. In biannual meetings with this panel, we present and discuss planned, ongoing and recently published research at our institute. In addition, we reach out to relevant representatives for feedback when needed, e.g. for grant applications.

The representatives have contributed patient perspectives to this and preceding studies aiming to improve patient outcome prediction after surgery in CRC. They fully endorse our research objective and are eager to see research results implemented in the clinic.

Otherwise, patients or the public was not directly involved in the design, recruitment or conduct of this study. We do, however, expect that members of our panel will be involved in the dissemination of the study results, as they have been on earlier occasions.

%% file: figure1.tex

\begin{figure}
    \centering
    \includegraphics[width=0.9\linewidth, height=0.65\textheight, keepaspectratio]{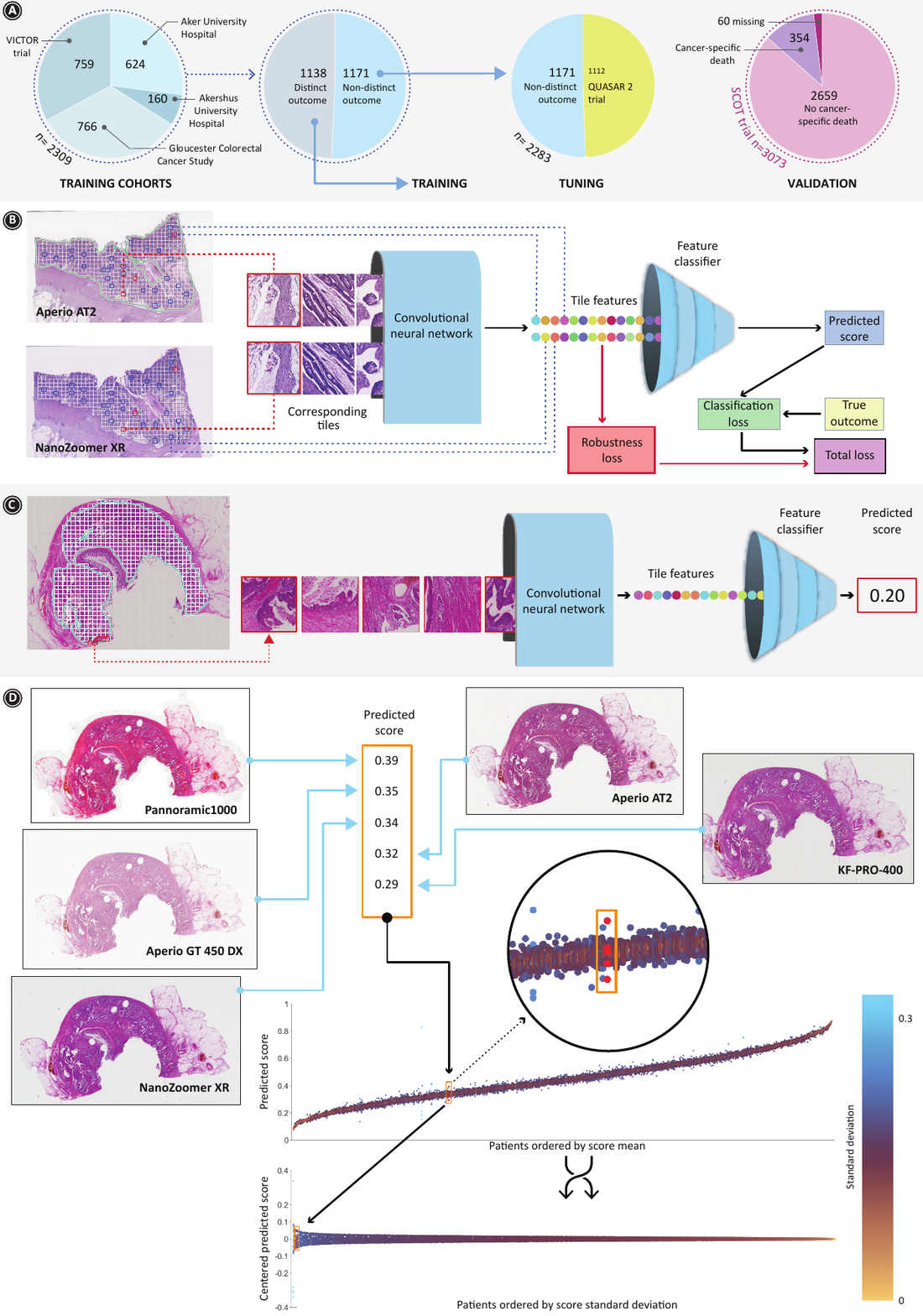}
    \caption{\textbf{Training and inference pipeline.}\\
    (A) Models were trained on data from four cohorts using distinct outcome cases, defined as patients with either cancer-specific death before 3 years or recurrence-free survival for at least 5 years. The QUASAR 2 dataset was used together with non-distinct cases from the training cohorts to select model parameters and training length. The validation used data from TransSCOT, the translational arm of the SCOT trial. (B) In each training iteration, collections of Aperio AT2 tiles and corresponding NanoZoomer XR tiles are sampled and processed by the convolutional neural network to generate tile features. Differences between corresponding tiles features from the two scanners represent a robustness loss, while a classification loss encourages prediction scores in line with the true outcomes. Together, these provides the loss function to be minimised in the training, their relative weight being adjusted within the tuning process. (C) When evaluating patients in tuning and validation, the WSI are processed by the trained convolutional neural network to produce tile features that are subsequently combined to yield the final prediction score. (D) To determine prediction score variation between scanners, WSIs scanned by five different scanners were classified by the same model to yield five distinct prediction scores. The example slide is one of the worst cases, with over 99\% of cases having lower standard deviation between the five scores from the scanners. The middle plot shows the five prediction scores for all patients ordered by their average prediction score, and each is coloured by the standard deviation of the patient scores. The bottom plot shows the same scores, but patients are ordered by score standard deviation, and scores are centred around their patient score range's centre value.}
    \label{fig1:development}
\end{figure}

%% file: 05_results.tex
\input{table1}
\section*{Results}
\subsection*{DoMore-v1-R-CRC accurately predicts outcome irrespective of scanner}
Table 1 summarises the baseline characteristics of each cohort (for details, see supplemental Protocol section 3.1 and supplemental Protocol amendment).

In the primary analysis of the 2959 patients with Aperio AT2 results and non-missing CSS data, the DoMore-v1-R-CRC marker predicted CSS with a HR of 3.70 (95\% CI 2.92-4.69) for poor vs good prognosis and 2.33 (95\% CI 1.71-3.17) for uncertain vs good prognosis (Figure 2A; for separate results on 10$\times$ and 40$\times$, see supplemental figure S2). Similar HRs were observed for the four other scanners (supplemental figure S3).

\input{figure2}

In the 2622 patients with non-missing CSS data and results from all five scanners, the c-index of DoMore-v1-R-CRC for 5-year CSS was very consistent across scanners, ranging from 0.684 to 0.688 for the score and from 0.658 to 0.663 for the categorical marker (supplemental table S1B). Notably, this prediction consistency was also evident on a per-patient level (Figure 1D).

\subsection*{Substantial robustness gains over alternative models}
Compared to the previous DoMore-v1-CRC marker, DoMore-v1-R-CRC shows statistically similar but numerically higher HR and c-index, while its score inconsistency is more than five times lower (Figure 3A-C; supplemental tables S1-S3; supplemental figure S4). To investigate the contribution of different methodological improvements to the increased robustness, ablation studies with the same experimental setup were conducted (supplemental methods section 1.6). Including strong augmentation alone had moderate effects on robustness, while robustness substantially improved when combined with equal augmentations on all instances in a bag (Figure 3; supplemental figures S4-S6, S9-S11; supplemental table S4). Finally, addition of the loss component enforcing similarity between predictions of the same physical region imaged on different scanners further enhanced robustness notably, particularly for the 40× models (Figure 3; supplemental figures S4-S6). A separate ablation study applied the paired tiles loss on corresponding, independently distorted Aperio AT2 tiles. The resulting models showed inferior robustness compared to the models when the paired tiles loss applied two scanners (supplemental figures S4-S6, S12).

The increased consistency of the robust marker translated into a substantial decrease in the proportion of patients classified as good prognosis with one scanner and poor with another. While this occurred for 9.97\% and 7.28\% of the patients for the two previous DoMore-v1 markers DoMore-v1-CRC and DoMore-v1-CE-CRC, respectively, it occurred for only 0.12\% of the patients for the DoMore-v1-R-CRC marker (Figure 3D; for correspondence between markers, see supplemental table S5). Also, for the markers’ 10$\times$ and 40$\times$ components, a substantial increase in robustness and minor increase in HR and c-index were observed (Figure 3B-D; supplemental results section 2.1; supplemental figures S5-S6). The improved robustness is further illustrated in scatter plots visualising the discrepancy in score between scanners for different markers (Figure 3E; supplemental figures S7-S9).

To compare the DoMore-v1-R-CRC marker with currently common approaches in computational pathology, eight foundation models for histopathology were trained using the same training dataset (supplemental methods section 1.7). On the QUASAR 2 dataset used for testing, many foundation models had prognostic performance comparable to DoMore-v1-R-CRC, but robustness only on level with the previous DoMore-v1 markers (supplemental figures S13-S14).

\input{figure3}

\subsection*{Consistent predictions irrespective of the laboratory handling the slides}
To assess the robustness of the new marker on slides prepared elsewhere, and on different scanners, we analysed the original WSIs of the 4 µm sections from TransSCOT. Only a minority of these WSIs (1107 of 3126) passed the normal quality control at ICGI. However, the prognostic value of the DoMore-v1-R-CRC marker was similar for WSIs that passed quality control and those that did not (Figure 4A; supplemental figure S15). On average, 2.52\% of the patients showed opposite prediction (good vs. poor) between the original and new sections (supplemental results section 2.2). Because these WSIs are derived from different slides, it is as expected that this difference exceeds what was observed between WSIs of the new sections.

\input{Figure4}

In an analysis of the groups of slides that failed the quality control due to inaccurate flat-field correction, out-of-focus WSIs, ink markings, contaminations, or air artefacts (supplemental Protocol section 4), the c-index of the marker was similar to that obtained from the corresponding Aperio AT2 WSIs of the new sections (Figure 4B).

\subsection*{Integration with established markers increases prognostic performance}
In a predefined secondary analysis, the CAPAI decision support system (supplemental figure S16) predicted CSS with an HR of 8.00 (95\% CI 5.79-11.05) for high-risk vs low-risk and 2.95 (95\% CI 2.08-4.20) for intermediate-risk vs low-risk (Figure 2B). The estimated 3-year CSS was 98.6\% (95\% CI 97.8\%-99.2\%) for low-risk patients, 94.2\% (95\% CI 92.5\%-95.5\%) for intermediate-risk, and 83.0\% (95\% CI 80.1\%-85.5\%) for high-risk (supplemental table S6; for other endpoints, see supplemental figure S17). In an exploratory analysis, Cox regression was used to develop a CDSS using SCOT data (CAPAI-B), with initial evaluation also on SCOT. For comparison to the tree-based CAPAI, the continuous score was categorised. This categorised marker incorporating DoMore-v1-R-CRC, pT stages, pN substages, and the number of sampled lymph nodes ($<$12 vs. $\geq$12) provided a modest improvement in discrimination over the tree-based CAPAI (c-index 0.723 vs. 0.715). Adding further variables into the model (CAPAI-E) resulted in only marginal increases in the c-index (supplemental results section 2.3; supplemental tables S7 and S8). When tested on the QUASAR 2 cohort, CAPAI-B achieved nearly as high c-indexes as on SCOT (0.743 vs. 0.753 for the continuous scores, both at 0.723 when categorised; see also supplemental figure S18).

In an exploratory analysis, we assessed calibration in the cohort not used for prediction model development (supplemental methods section 1.8). The HR of the continuous DoMore-v1-R-CRC score was similar in QUASAR 2 and SCOT (7.01, 95\% CI 4.47-11.00, and 6.36, 95\% CI 4.68-8.63, respectively, per 0.5 increase in score), supporting the transfer of fixed coefficients between the cohorts. With the original baseline survival, the overall 5-year risk of cancer-specific death was over-predicted for the DoMore-v1-R-CRC score alone in SCOT (observed to expected ratio [O/E] 0.75, 95\% CI 0.68-0.82) and under-predicted for CAPAI-B in QUASAR 2 (O/E 1.33, 95\% CI 1.14-1.56), consistent with differences in trial treatment and clinical era when the trials were performed. With the baseline survival updated to the prediction model validation cohort and all regression coefficients fixed from the prediction model development cohort, the O/E was close to 1 (0.99, 95\% CI 0.90-1.10, and 0.96, 95\% CI 0.83-1.13, respectively), and predicted and observed 5-year CSS agreed well across deciles of predicted survival (supplemental figure S19). The calibration slopes, which do not depend on the baseline survival, were close to 1 for both the DoMore-v1-R-CRC score alone in SCOT (0.95, 95\% CI 0.79-1.11) and CAPAI-B in QUASAR 2 (1.09, 95\% CI 0.91-1.27). Supplemental table S9 gives the observed 3- and 5-year CSS for each risk group of the categorised models in both SCOT and QUASAR 2.

\subsection*{Alternative four-grouped marker identifies patients with very poor prognosis}
In a predefined secondary analysis, the four-grouped DoMore-v1-R-CRC marker identified a small subgroup with very poor prognosis (Figure 2C; supplemental figures S20-S21). The marker remained statistically significant in multivariable analysis with standard clinicopathological variables (Figure 2D; for correlation with other markers, see supplemental table S10).

\subsection*{Similar prognostic ability across treatment subgroups}
Exploratory analysis revealed a correlation between DoMore-v1-R-CRC score and morphological subtype, but indicated similar prognostic performance in mucinous cases as in other adenocarcinomas (supplemental figure S22).
There was no significant difference in CSS between patients receiving 3 and 6 months of adjuvant chemotherapy, neither in analysis of all patients or in subgroups defined by the CAPAI or the four-grouped DoMore-v1-R-CRC marker (supplemental figures S23-S26).

\subsection*{Possibly lower prognostic value in cases with especially small tumour region}
In a predefined secondary analysis, a 0.189 (95\% CI -0.007-0.399) lower c-index was observed in the 62 (2.1\%) patients with 50 or fewer 10$\times$-tiles compared to the other patients. Although a non-significant difference, a warning might be appropriate, and analyses of alternative thresholds supported 50 tiles as a reasonable cutoff (supplemental results section 2.4).

%% file: table1.tex
\begin{table}[p] 
\centering
\caption{Baseline characteristics of analysed patients by dataset}
\label{tab:baseline_characteristics}
\footnotesize 
\renewcommand{\arraystretch}{0.88} 
\setlength{\tabcolsep}{4pt} 

\begin{tabular}{lcccc}
\toprule
\textbf{Characteristic} & \multicolumn{2}{c}{\textbf{Development dataset}} & \textbf{Tuning} & \textbf{Validation dataset} \\
\cmidrule(lr){2-3}
& \textbf{Distinct} & \textbf{Non-distinct} & \textbf{QUASAR 2} & \textbf{SCOT} \\
\midrule
Patients & 1138 & 1171 & 1112 & 3073 \\
Age, years & 67 (59--74) & 71 (63--78) & 65 (59--71) & 65 (58--70) \\
\addlinespace[3pt]
\multicolumn{5}{l}{\textit{Sex}} \\
Female & 522 (45\%) & 495 (42\%) & 474 (43\%) & 1201 (39\%) \\
Male & 616 (54\%) & 676 (57\%) & 638 (57\%) & 1872 (61\%) \\
\addlinespace[3pt]
\multicolumn{5}{l}{\textit{pN stage}} \\
pN0 & 623 (54\%) & 679 (57\%) & 398 (36\%) & 565 (18\%) \\
pN1 & 340 (29\%) & 337 (28\%) & 507 (46\%) & 1755 (57\%) \\
pN2 & 162 (14\%) & 141 (12\%) & 182 (16\%) & 753 (25\%) \\
Missing & 13 (1\%) & 14 (1\%) & 25 (2\%) & 0 \\
\addlinespace[3pt]
\multicolumn{5}{l}{\textit{pN substage}\textsuperscript{a}} \\
pN0 & 621 (54\%) & 677 (57\%) & 398 (36\%) & 565 (18\%) \\
pN1a & 138 (12\%) & 149 (12\%) & 273 (25\%) & 922 (30\%) \\
pN1b & 158 (13\%) & 166 (14\%) & 234 (21\%) & 832 (27\%) \\
pN2a & 82 (7\%) & 90 (7\%) & 106 (10\%) & 494 (16\%) \\
pN2b & 70 (6\%) & 48 (4\%) & 73 (7\%) & 259 (8\%) \\
Missing & 69 (6\%) & 41 (3\%) & 28 (3\%) & 1 (0\%) \\
\addlinespace[3pt]
\multicolumn{5}{l}{\textit{pT stage}} \\
pT1 & 35 (3\%) & 21 (1\%) & 18 (2\%) & 70 (2\%) \\
pT2 & 145 (12\%) & 103 (8\%) & 70 (6\%) & 259 (8\%) \\
pT3 & 724 (63\%) & 770 (65\%) & 583 (52\%) & 1800 (59\%) \\
pT4 & 221 (19\%) & 264 (22\%) & 392 (35\%) & 944 (31\%) \\
Missing & 13 (1\%) & 13 (1\%) & 49 (4\%) & 0 \\
\addlinespace[3pt]
\multicolumn{5}{l}{\textit{Number of lymph nodes sampled}} \\
12 or more & 511 (44\%) & 643 (54\%) & 828 (74\%) & 2586 (84\%) \\
Less than 12 & 485 (42\%) & 446 (38\%) & 244 (22\%) & 481 (16\%) \\
Missing & 142 (12\%) & 82 (7\%) & 40 (4\%) & 6 (0\%) \\
\addlinespace[3pt]
\multicolumn{5}{l}{\textit{Histological grade}} \\
Well or moderately diff. & 951 (83\%) & 975 (83\%) & 884 (79\%) & 2631 (86\%) \\
Poorly differentiated & 167 (14\%) & 178 (15\%) & 171 (15\%) & 405 (13\%) \\
Missing & 20 (1\%) & 18 (1\%) & 57 (5\%) & 37 (1\%) \\
\addlinespace[3pt]
\multicolumn{5}{l}{\textit{Sidedness}} \\
Left-sided & 650 (57\%) & 711 (60\%) & 615 (55\%) & 1909 (62\%) \\
Right-sided & 413 (36\%) & 345 (29\%) & 449 (40\%) & 1158 (38\%) \\
Missing & 75 (6\%) & 115 (9\%) & 48 (4\%) & 6 (0\%) \\
\addlinespace[3pt]
\multicolumn{5}{l}{\textit{Venous vascular invasion}} \\
No & 332 (29\%) & 255 (21\%) & 634 (57\%) & 1546 (50\%) \\
Yes & 73 (6\%) & 56 (4\%) & 430 (39\%) & 1482 (48\%) \\
Missing & 733 (64\%) & 860 (73\%) & 48 (4\%) & 45 (1\%) \\
\addlinespace[3pt]
\multicolumn{5}{l}{\textit{Perineural and/or lymphovascular invasion}} \\
No & 525 (46\%) & 545 (46\%) & 576 (52\%) & 1473 (48\%) \\
Yes & 255 (22\%) & 336 (28\%) & 491 (44\%) & 1564 (51\%) \\
Missing & 358 (31\%) & 290 (24\%) & 45 (4\%) & 36 (1\%) \\
\addlinespace[3pt]
\multicolumn{5}{l}{\textit{Mismatch repair deficiency (dMMR)}} \\
No & 721 (63\%) & 630 (53\%) & 907 (82\%) & 1680 (55\%) \\
Yes & 148 (13\%) & 103 (8\%) & 132 (12\%) & 226 (7\%) \\
Missing & 269 (23\%) & 438 (37\%) & 73 (7\%) & 1167 (38\%) \\
\addlinespace[3pt]
\multicolumn{5}{l}{\textit{Adjuvant chemotherapy}} \\
No & 634 (55\%) & 669 (57\%) & 0 & 0 \\
Yes & 344 (30\%) & 255 (21\%) & 1112 (100\%) & 3073 (100\%) \\
Missing & 160 (14\%) & 247 (21\%) & 0 & 0 \\
\addlinespace[3pt]
5-year follow-up time, years & 5.0 (4.8--5.0) & 3.5 (1.9--4.6) & 4.7 (3.4--5.0) & 5.0 (4.8--5.0) \\
\bottomrule
\end{tabular}

\vspace{4pt}
\parbox{\linewidth}{\raggedright \scriptsize
Age and follow-up time are presented as median (IQR); other data are presented as n (\%).\\
\textsuperscript{a}Defined using number of lymph nodes involved, data not available to identify patients with pN1c.}
\end{table}

%% file: figure2.tex

\begin{figure}[!hb]
    \centering
    \includegraphics[width=\linewidth]{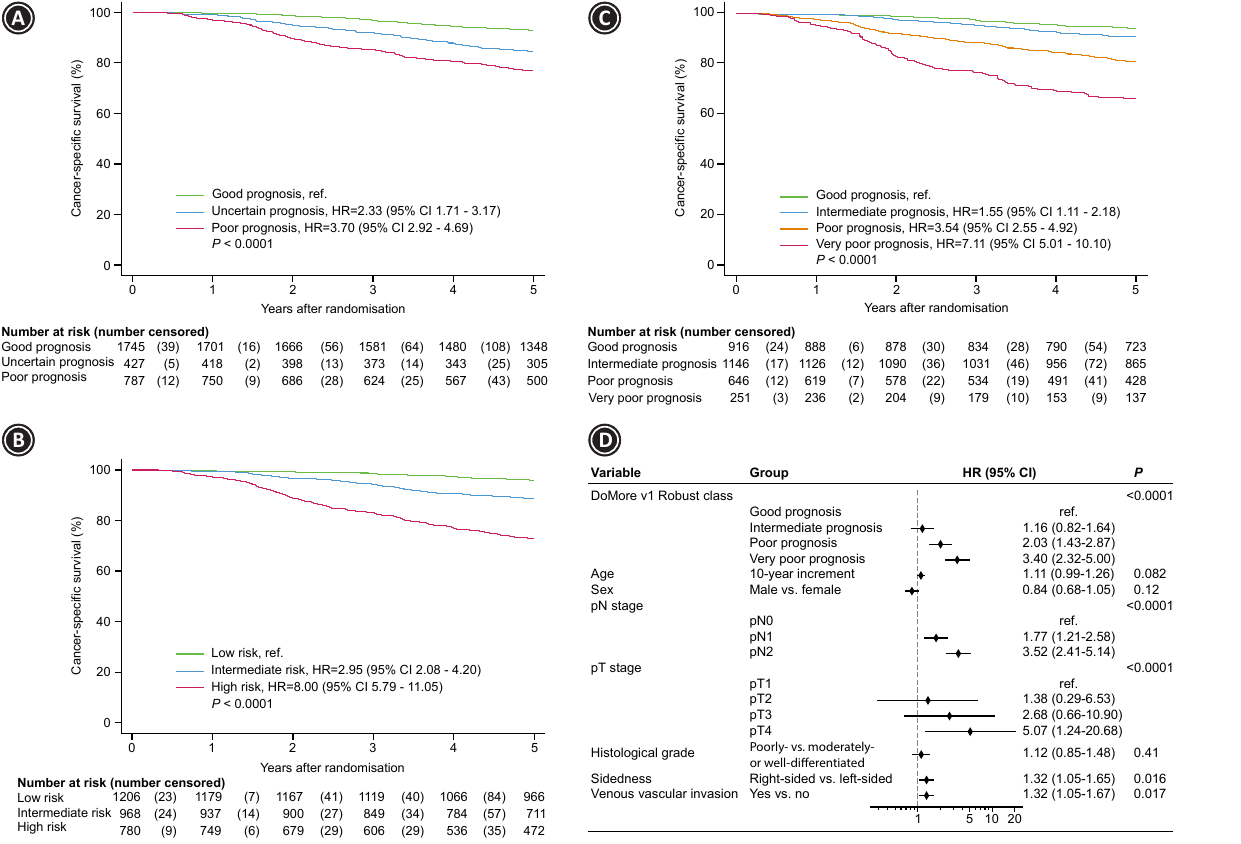}
    \caption{\textbf{Cancer-specific survival analysis in the TransSCOT validation cohort with Aperio AT2 whole-slide images (WSIs).}\\
    (A) Univariable analysis of the DoMore-v1-R-CRC marker. (B) Univariable analysis of the Combined Analysis of Pathologists and Artificial Intelligence (CAPAI) system. (C) Univariable analysis of the DoMore-v1-R-CRC marker with four categories. (D) Multivariable analysis of the DoMore-v1-R-CRC marker with four categories. Of the 2959 patients included in corresponding univariable analysis of the marker (of which 347 patients had recorded cancer-specific death and 2612 had not), 2880 (340 with recorded cancer-specific death and 2540 without) had complete data and were included in the multivariable analysis. CI = confidence interval; HR = hazard ratio.}
    \label{fig2:kaplan-meier}
\end{figure}

%% file: figure3.tex

\begin{figure}[p]
    \centering
    \includegraphics[width=0.75\linewidth, height=0.65\textheight, keepaspectratio]{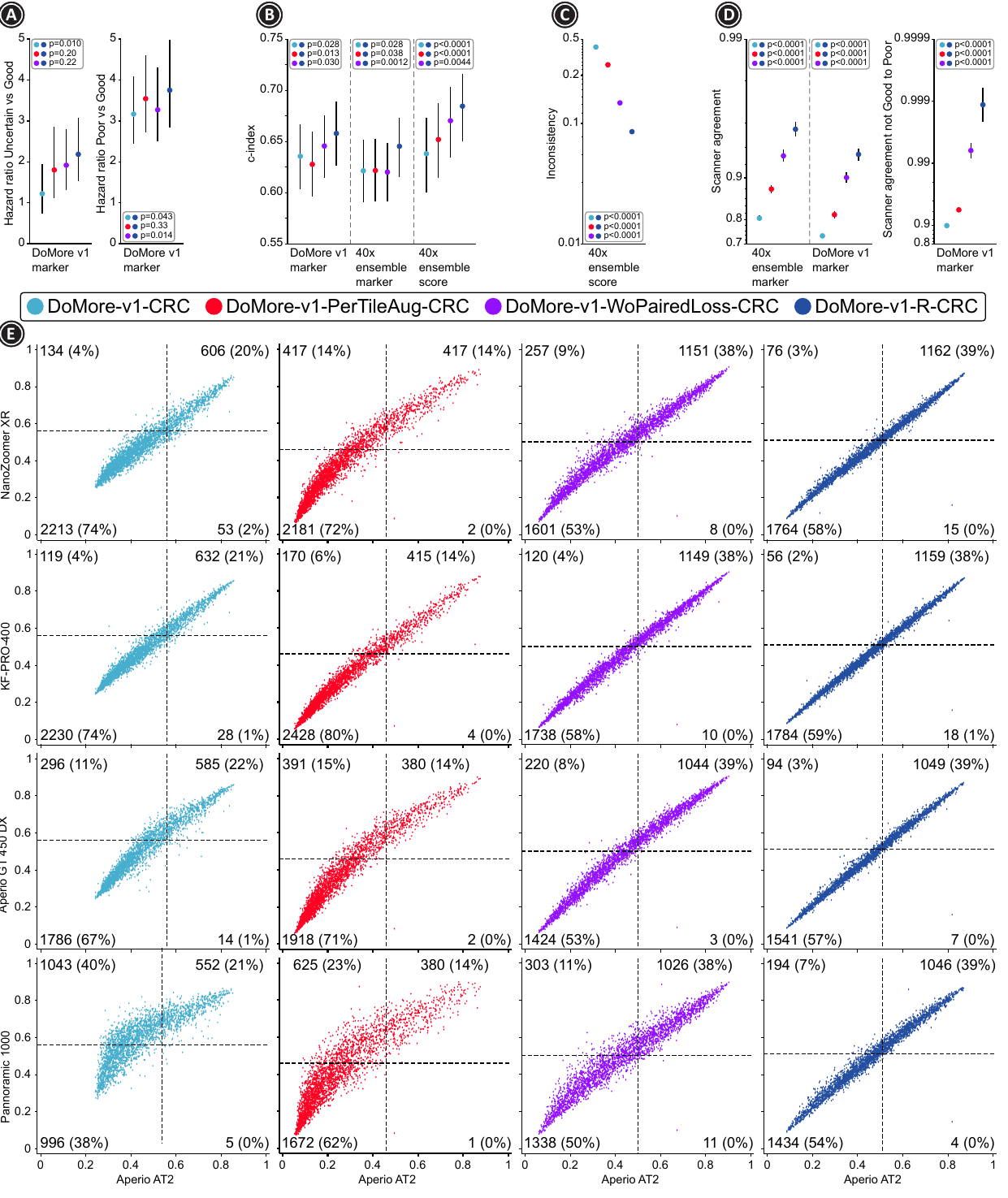}
    \caption{\textbf{Comparison of DoMore v1 variants in the SCOT validation cohort.}\\
    (A) to (D): Comparison of DoMore-v1-CRC, DoMore-v1-R-CRC and models with distortions similar to DoMore-v1-R-CRC but without the paired tile loss: DoMore-v1-PerTileAug: Distortions added separately for each instance in a Bag; DoMore-v1-WoPairedLoss: Equal distortions added for all instances in a bag. Data from the 2458 patients that were successfully assessed on all five scanners and with non-missing data on cancer-specific survival. The 10$\times$ and 40$\times$ ensemble scores used to compute the hazard ratio (A) and c-index (B) are computed by averaging the 10$\times$ and 40$\times$ ensemble scores over all five scanners. The inconsistency metric (C) measures the normalised average score standard deviation as defined in supplemental methods section 1.4.1. The scanner agreement metrics (D) measures the proportion of patients that did not change classification (between good and uncertain prognosis, or uncertain and poor prognosis, or good and poor prognosis for ``Scanner agreement equal'', while only between good and poor prognosis for ``Scanner agreement not good to poor'') from one scanner to another averaged over all scanner pairs as defined in supplemental methods section 1.4.3. (E) 40$\times$ ensemble scores on Aperio AT2 vs. the other four scanners for the DoMore-v1-CRC marker, the DoMore-v1-R-CRC marker, and their two intermediate variants tested as ablation studies. Each plot is divided into four quadrants by their respective 40$\times$ classification threshold (0.56 for DoMore-v1-CRC, 0.46 for DoMore-v1-PerTileAug-CRC, 0.5 for DoMore-v1-WoPairedLoss-CRC, and 0.51 for DoMore-v1-R-CRC). In each quadrant, the counts denote the number of patients classified as poor prognosis on both scanners (top right), good prognosis on Aperio AT2 and poor prognosis on the other scanner (top left), good prognosis on both scanners (bottom left), poor prognosis on Aperio AT2 and good prognosis on the other scanner (bottom right). The total patient count in each plot is the number of patients that were successfully assessed on both scanners for the relevant DoMore v1 variants.}
    \label{fig3:model-comp}
\end{figure}

%% file: Figure4.tex

\begin{figure}[p]
    \centering
    \includegraphics[width=0.9\linewidth, height=0.75\textheight, keepaspectratio]{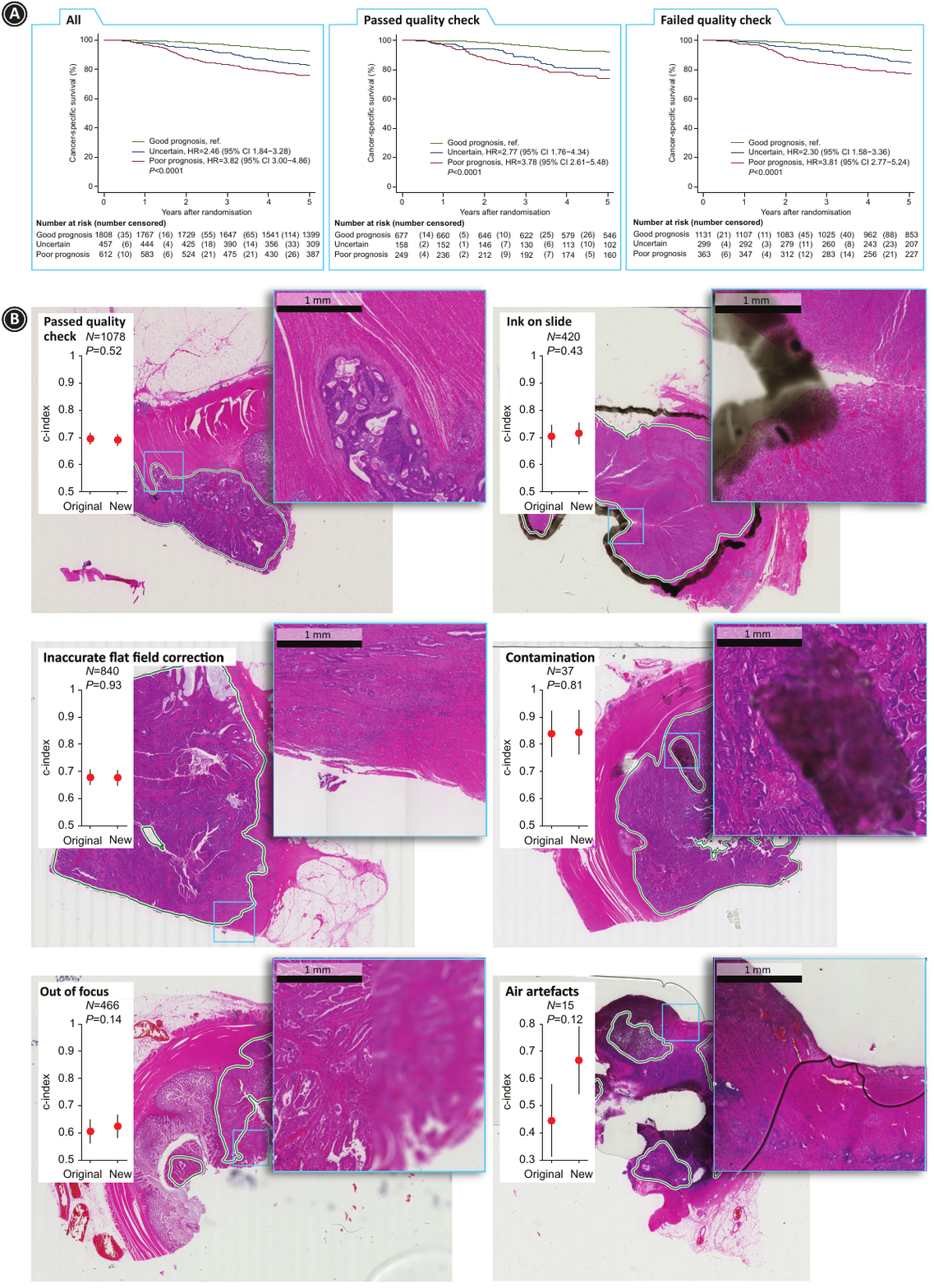}
    \caption{\textbf{Performance on whole-slide images (WSIs) of original sections.}\\
    (A) Univariable analysis of cancer-specific survival by the DoMore-v1-R-CRC marker when evaluating WSIs of the original sections: those that passed the quality check, those that failed, and those two groups combined. (B) Comparison of c-index for DoMore-v1-R-CRC score when evaluating WSIs of the original sections (called ``Original'') and Aperio AT2 WSIs of new slides from the same patients (called ``New''). Patients not evaluated on both WSIs are excluded from this comparison. The patient group termed ``Passed quality check'' is the patients with WSIs of original sections that passed the quality check at the Institute for Cancer Genetics and Informatics (ICGI), Oslo, Norway. The predefined analyses in the validation protocol that used original sections analysed only these patients (supplemental Protocol section 5.2). The other patient groups are named according to their exclusion reason: ``Inaccurate flat field correction'', ``Out of focus'', ``Ink on slide'', ``Contamination'', and ``Air artefacts''. For each patient group, the plot shows the mean c-index with its standard error, the P value for the comparison of c-indices, and an example WSI that illustrates the patient group together with a detailed crop.}
    \label{fig4:original-section}
\end{figure}

%% file: 06_discussion.tex
\section*{Discussion}
In this study, we demonstrated that a widespread robustness issue in computational pathology can be substantially reduced by training with strong augmentation on bag-level and enforcing similarity between images of the same slide from two different scanners. This approach was used to develop the DoMore-v1-R-CRC marker, which predicted outcome after CRC resection consistently and accurately at the individual patient level, across different equipment and laboratories using different tissue section thicknesses and imaging settings, thereby facilitating its implementation into routine clinical practice to personalise adjuvant therapy. 

In computational pathology, vagaries in laboratory routines and equipment can introduce differences in WSIs; thus, robust models should ignore these differences to ensure safe decentralised use. Nevertheless, studies have demonstrated how model performance tend to be sensitive to technical factors, including the tissue source site.\cite{Huang2025} While augmentation and image normalisation are common approaches, these methods often do not produce sufficiently robust models by themselves, which encourage the development of innovative techniques.\cite{Faryna2024} Recently published foundation models for computational pathology are trained in a self-supervised manner on vast amounts of data. Although they are designed to serve as a basis for task-specific use, and offer a versatile basis for pathology tasks, they remain susceptible to technical and non-technical biases.\cite{Henriksen2026, Huang2025, Carloni2025, Vaidya2024, Mulliqi2025} Current strategies to mitigate this, such as adding tile embedding loss terms and optimising the downstream task-specific part of the network, will leave the foundation model itself unchanged.\cite{Henriksen2026, Huang2025, Carloni2025} In this present study, we show that similar approaches improve robustness substantially more when applied to end-to-end train models, suggesting the importance of learning to ignore non-biological information throughout the network. Both the well-validated marker by Jiang et al. \cite{Jiang2024} and our biomarker demonstrate good, and seemingly comparable, prognostic performance. Both emphasise generalisation, but the marker of Jiang et al. focus on good cross-population generalisability, whereas our marker achieve high robustness to sample-preparation variability. 

Using the large TransSCOT cohort, we also tested additional markers and decision systems. Thresholding the ensemble of the 10$\times$ and 40$\times$ scores allow a straightforward definition of additional subgroups, and in a predefined secondary analysis, we defined a group of those with the highest scores. This group showed very poor prognosis, and the group may thus potentially be used as an indicator for more aggressive adjuvant therapy or closer follow-up.

In current guidelines, decisions on adjuvant treatment are typically based on several biomarkers, often structured as an implicit decision tree.\cite{Argiles2020, Baxter2022} With the growing number of available biomarkers, it may be advantageous to formalise this process into a CDSS, as previously presented for CRC.\cite{Kleppe2022} For TransSCOT, we both evaluated the predefined tree-based CAPAI -system and explored a regression-based approach. Tree-based systems allow for independent assessment of the new marker across combinations of pT and pN, whereas regression-based models provide continuous risk scores. Adding tumour perforation, perineural and/or lymphovascular invasion, and obstruction to the regression-based system yielded limited gains in TransSCOT, but their role in refining CDSS warrants further study, particularly in stage II where they currently guide adjuvant chemotherapy decisions.\cite{Argiles2020}

The CDSS might be further enhanced by integrating emerging biomarkers not yet fully established. One important class of such markers relates to the tumour’s immune microenvironment, e.g., using Immunoscore.\cite{Domingo2024} Moreover, circulating tumour DNA (ctDNA) appears particularly promising given its high positive predictive value for detecting early recurrences, and Loeffler et al. recently showed that it integrates well with a computational pathology marker.\cite{Loeffler2025}

Some slides contained only small amounts of tumour tissue, resulting in few tiles and potentially reduced prognostic accuracy, e.g., because the slide might not be representative of the tumour. Our analysis suggested reduced performance with 50 or less 10$\times$ tiles, indicating that users should be warned in these few cases. 

As SCOT only included high-risk stage II patients (18\% of the cohort) receiving dual-drug therapy, the results may not be representative of the broader stage II population. Validation and testing were conducted using externally prepared materials, including slides of varying thickness. However, some sources of variability in sample preparation may not have been fully captured. These limitations may necessitate further methodological refinements or training on data from more than two scanners. While requiring multiple WSIs of the same slide may be infeasible, we found substantially increased robustness also when using one WSI per slide and artificially creating multiple variants of it, although performance was better with multiple real WSIs. Despite robust evidence from predefined external validation, prospective controlled trials remain the gold standard for demonstrating the effect of new medical treatment strategies. To address this, we are in the final stages of preparing a prospective controlled trial applying CAPAI combined with ctDNA to select patients for adjuvant treatment. Finally, the biological interpretability of the DoMore-v1-R-CRC is limited and should be addressed in future research.

Combining strong augmentation on bag-level with the conceptually simple methodological refinement of enforcing similar predictions for corresponding image areas from different scanners allowed development of deep learning models that predicted consistently despite technical variations between laboratories and equipment. Promising results support the suitability of decentralised use of DoMore-v1-R-CRC. Biomarker robustness may be critical for reliable adjuvant therapy selection and, by extension, for translating computational pathology into clinical practice.

%% file: 07_declarations.tex
\clearpage
\subsection*{Contributors}
ED, JH, RWW, JE, AN, NAS, IT, JMLR, JS, YN, RSK, MN, DNC, DJK provided access to samples, clinical data and pathological data. IK, JAN, HAA and MLK were responsible for sample preparation and imaging. JK, O-JS, WK, MP, MLK, KC and AK decided which samples to include. JK, O-JS, SDR, ALH, and SK processed the digital images and performed the machine learning. JK, O-JS, KL, and AK did the statistical analyses. JK, O-JS, KL, MP, JAN, JMLR, JS, YN, MN, TSH, DJK, and AK interpreted the data and analyses. JK, O-JS, KL, SDR, ALH, WK, and AK wrote the first draft of the manuscript, and all authors reviewed, contributed to, and approved the manuscript. AK had the final responsibility for the decision to submit for publication.

\subsection*{Acknowledgements}
The authors thank our dear colleague and friend H{\aa}vard Emil Danielsen who initiated the project and sadly died all too young in the autumn of 2023. Separately, we thank the laboratory and technical personnel at ICGI for sample preparation and assistance; Marian Seiergren for help with figures; Ortomedic AS for providing the Aperio GT450DX scanner on a rental basis; the patient representatives from NORILCO participating in the ICGI user panel; the personnel at Akershus University Hospital, Oslo University Hospital (Aker Hospital), Cheltenham General Hospital for sample preparation and access to materials; the participating centres in the SCOT, QUASAR 2 and VICTOR trials; and all contributing patients.

\subsection*{Funding}
This study was funded by The Research Council of Norway through its IKTPLUSS Lighthouse programme (grant number 259204, project name DoMore!) and through its FORNY2020 programme (grant number 309610, project name In silico pathology – from bench to bedside). The SCOT trial was supported by the Medical Research Council (transferred to NETSCC—Efficacy and Mechanism Evaluation; grant reference G0601705), the Swedish Cancer Society, and Cancer Research UK Core Clinical Trials Unit Funding (Funding Ref: C6716/A9894); translational analyses were funded by The Oxford NIHR Comprehensive Biomedical Research Centre (BRC). The views expressed are those of the authors and not necessarily those of The Research Council of Norway, NHS, the NIHR, or the Department of Health. DNC is funded by a Cancer Research UK Senior Cancer Research Fellowship (RCCSCF-Nov24/100001).

The funders had no role in study design, data collection, data analysis, data interpretation, writing the report, or the decision to submit the paper for publication. The corresponding author had full access to all data and the final responsibility to submit for publication.

\subsection*{Competing interests}
HAA, TSH, DJK, WK, AK, KL, MN, MP, SDR, O-JS report having shares in DoMore Diagnostics. KL reports being a board member of DoMore Diagnostics. SDR and ALH report being employed by DoMore Diagnostics. TSH, KL, O-JS report filing a patent application titled “Histological image analysis” with International Patent Number PCT/EP2018/080828. TSH, AK, KL, SDR, OJ-S report filing a patent application titled “Histological image analysis” with International Patent Application Number PCT/EP2020/076090. All remaining authors have declared no conflicts of interest.

\subsection*{Data availability statement}
Individual patient level data can be made available to other researchers upon reasonable request by contacting the corresponding author, subject to approval by the relevant employees or review board at the institutions that provided the original data.

%% file: 09_appendix.tex
\clearpage
\section*{Appendix}
The TransSCOT Trial Management Group includes (alphabetical order):\\
D. Church$^{1}$, E. Domingo$^{2}$, J. Edwards$^{3}$, B. Glimelius$^{4}$, I. Gogenur$^{5}$, A. Harkin$^{6}$, J. Hay$^{7}$, T. Iveson$^{8}$, E. Jaeger$^{2}$, C. Kelly$^{6}$, R. Kerr$^{2}$, N. Maka$^{7}$, K. Oien$^{7}$, C. Orange$^{9}$, C. Palles$^{10}$, C. Roxburgh$^{3}$, O. Sansom$^{11}$, M. Saunders$^{12}$, I. Tomlinson$^{2}$.

\begin{enumerate}[nosep, leftmargin=*]
\item Cancer Genomics and Immunology Group, The Wellcome Centre for Human Genetics, University of Oxford UK
\item Department of Oncology, University of Oxford, UK
\item School of Cancer Sciences, University of Glasgow, Glasgow, UK
\item Uppsala University, Uppsala, Sweden
\item Centre for Surgical Science, Zealand University Hospital, Denmark
\item CRUK Glasgow Clinical Trials Unit, University of Glasgow, Glasgow, UK
\item Glasgow Tissue Research Facility, University of Glasgow, Queen Elizabeth University Hospital, Glasgow, UK
\item University of Southampton, Southampton, UK
\item NHS Greater Glasgow and Clyde Biorepository, Glasgow, UK
\item University of Birmingham, Birmingham, UK
\item CRUK Beatson Institute of Cancer Research, Garscube Estate, Glasgow, UK
\item The Christie NHS Foundation Trust, Manchester, UK
\end{enumerate}